\documentclass[10pt,letterpaper]{article}

\usepackage[shownumpages,citingstyle=authoryear,bibliostyle=plainnat,bibfile=references,boxrule=0.7pt]{brainlab}
\usepackage{textcomp}

\titlespacing*{\paragraph}{0pt}{2pt}{1em}
\makeatletter
\newcommand{\finishwrap}{%
  \par
  \ifnum\c@WF@wrappedlines>\@ne
    \vspace{2\baselineskip}%
  \fi
  \WFclear
}
\makeatother
\hypersetup{
  colorlinks=true,allcolors=braincolor,
  pdftitle={Hidden Tokenization Tax in Diffusion Language Models},
  pdfauthor={Ekaterina Alimaskina, Vsevolod Piskunov, Gleb Molodtsov, Aleksandr Beznosikov}
}

\renewcommand{\maketitlebox}{%
  \begin{braintitlebox}
    \noindent
    \begin{minipage}[t]{0.72\linewidth}
      \vspace{0pt}{\LARGE\bfseries\papertitle\par}
    \end{minipage}\hfill
    \begin{minipage}[t]{0.27\linewidth}
      \vspace{0pt}\raggedleft
      \includegraphics[height=2.5em]{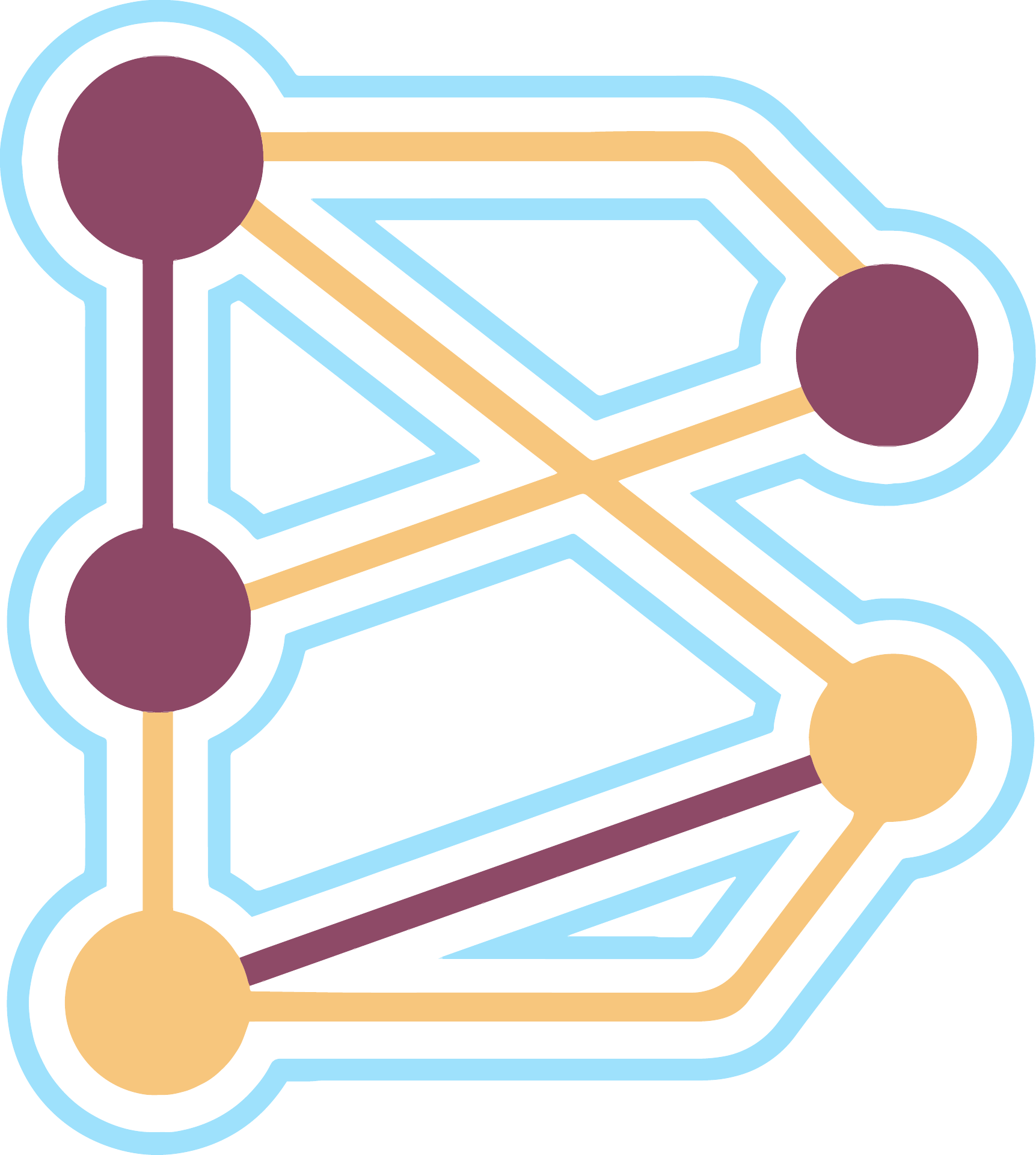}\hspace{.5em}%
      \includegraphics[height=2.3em]{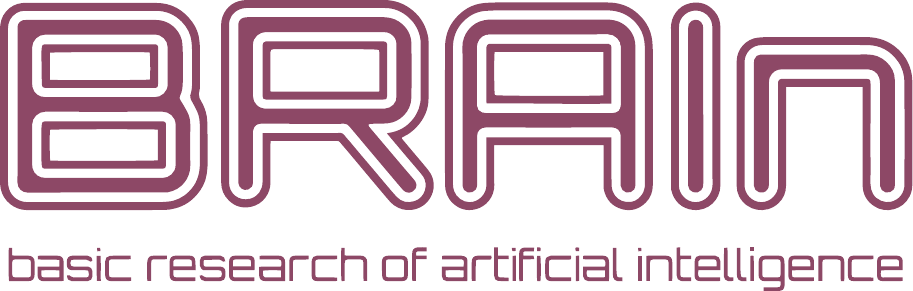}
    \end{minipage}
    \par\vspace{.8em}
    \noindent\brainauthors\par
    \ifdefempty{\affils}{}{\smallskip\noindent\affils\par}
    \ifdefempty{\braincode}{}{\smallskip\noindent\textbf{Code:} \braincode\par}
    \vspace{.7em}
    \noindent\abstracttext\par
  \end{braintitlebox}
  \vspace{.2em}
}
\renewcommand{\brainprintbibliography}{%
  \begingroup\small\setlength{\bibsep}{0pt plus .5pt}
  \bibliographystyle{plainnat}
  \bibliography{references}
  \endgroup
}

\RenewDocumentEnvironment{appendixpart}{}{%
  \par\bigskip
  \appendix
  \begin{tcolorbox}[
    colback=white,colframe=braincolor,width=\linewidth,
    arc=2mm,boxrule=0.7pt,left=10pt,right=10pt,top=3pt,bottom=3pt]
    \centering\textbf{\large Appendix}
  \end{tcolorbox}
  \small
  \setlength{\parskip}{.5pt plus .5pt minus .5pt}
}{}

\setbrainmeta{
  title={\fontsize{18}{18}\selectfont
    Hidden Tokenization Tax in\\Masked Diffusion Language Models},
    authors={%
    \normalfont\mdseries\normalsize
    \begin{tabularx}{\linewidth}{@{}>{\centering\arraybackslash}X >{\centering\arraybackslash}X@{}}
      \textbf{Ekaterina Alimaskina} & \textbf{Vsevolod Piskunov}\\
      {\small BRAIn Lab}          & {\small Yandex School of Data Analysis}\\
      {\small Yandex Research}    & \\[6pt]
      \textbf{Gleb Molodtsov}     & \textbf{Aleksandr Beznosikov}\\
      {\small BRAIn Lab}          & {\small BRAIn Lab}
    \end{tabularx}%
  },
  affiliations={},
  abstract={Masked diffusion language models generate text by revealing masked tokens, often several at once. Tokens revealed together can strongly depend on one another, especially when they belong to the same word. We study how tokenization shapes these dependencies and identify words as dependency groups. \textit{Revealing one token reduces the prediction loss of its partner more for within-word pairs than for cross-word pairs} matched on confidence, exact token distance, and decoding state. During training, independent masking often leaves words partially visible, and models learn to use these fragments. In contrast, during inference, confidence-ordered oracle reconstruction tends to leave words either fully visible or fully masked. Finer tokenization widens this mismatch and increases the loss gap between parallel and sequential reconstruction. \textit{Missed within-word conditioning is the largest component of this gap.}
Motivated by this, we test a simple rule that discourages revealing multiple pieces of the same predicted word in a single decoding step. In text infilling, it improves exact multi-piece word recovery and reduces external-LM conditional perplexity over confidence-based selection and matched shuffled groups.
Thus, we motivate co-designing tokenization, masking, and decoding order, especially for multilingual models.
}
}

\begin{document}
\maketitlebox

\section{Introduction}
\label{sec:introduction}

\begin{wrapfigure}{R}{0.49\textwidth}
\vspace{-2pt}
\centering
\includegraphics[width=\linewidth]{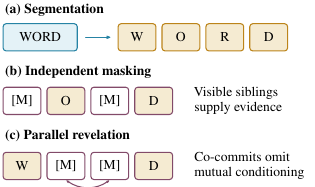}
\caption{{Masking and parallelism.} Visible siblings help. Parallel updates omit mutual conditioning.}
\label{fig:masking}
\end{wrapfigure}

Masked diffusion language models (MDLMs) reconstruct text by repeatedly predicting and revealing masked tokens \citep{sahoo2024,nie2025}. Training masks token positions independently, whereas decoding chooses which positions to reveal at each step, often several at once. The tokenizer defines these units of masking and prediction. Tokenization affects training cost and model quality \citep{ali2024}, and finer segmentation can carry a larger modeling penalty in masked diffusion than in autoregressive models \citep{lee2026}. Dependencies between pieces of the same word may help explain this sensitivity. A visible fragment helps predict the hidden pieces, but pieces predicted in parallel cannot condition on one another's newly revealed values (Figure~\ref{fig:masking}).

We vary segmentation in three models sharing architecture, initial weights, and vocabulary. Coarse, medium, and fine segmentations use progressively more pieces per word. We test pretrained \mbox{LLaDA-8B}.

Prior work links parallel decoding errors to ignored token dependencies. Existing methods select tokens using confidence-based criteria \citep{wu2025,kim2025klass} or spatial locality \citep{luxembourg2026,kong2025localleap}. We ask whether word membership captures dependencies beyond these signals. We compare same-word and cross-word pairs matched on both prediction confidences, exact token distance, and decoding state. Across two corpora and all four models, revealing a partner reduces prediction loss more for same-word pairs. Word membership captures dependencies that confidence and locality miss.

We compare which word fragments are visible during training and reconstruction. Independent masking often leaves words partly visible, especially under finer segmentation. Checkpoint probes on a separate segmentation grid show that the prediction benefit of visible same-word pieces grows during training before stabilizing.

Confidence-ordered reconstruction tends to leave words fully revealed or fully hidden. This pattern is consistent with completing a word soon after revealing its first piece. Hidden pieces then have few opportunities to use visible siblings. Models learn to use within-word clues supplied by training masks, but reconstruction often withholds those clues. Finer segmentation widens this mismatch.

We measure the cost of parallel reconstruction under two budgets: a fixed number of tokens per call and a fixed total number of calls. On the same source text, the fine model incurs a larger loss penalty relative to sequential reconstruction under both budgets. This matters for multilingual models because a shared tokenizer splits words into different numbers of pieces across languages \citep{rust2021,petrov2023}. Across six languages, more pieces per word are associated with more calls to approach each language's own reference loss.

These results suggest accounting for within-word dependencies in training masks and decoding schedules. Whole-word and span masking in BERT-style pretraining provide precedents for structured corruption \citep{google2019,joshi2020,levine2021}. We test a change to decoding: use approximate word boundaries from current predictions to discourage selecting several pieces of the same word in one call. At matched decoding budgets, this rule improves complete-word recovery and external-LM conditional perplexity relative to confidence-based selection and shuffled word groups.

\paragraph{Contributions.}
Our main contributions are summarized as follows:
\begin{itemize}[leftmargin=6mm,nosep,topsep=3pt]
\vspace{-2mm}
    \item We establish words as dependency groups beyond confidence and locality through matched same-word and cross-word interventions across four models and two corpora.
    \item We show that finer segmentation widens the training/reconstruction mismatch. Omitted within-word conditioning accounts for 56\% and 64\% of excess parallel loss in the medium and fine models, respectively.
    \item We turn these findings into a word-aware decoding rule that improves complete-word recovery and lowers external-LM conditional perplexity over confidence selection and shuffled groups with matched calls.
\end{itemize}

\section{Setup}
\label{sec:setup}

\paragraph{Models and segmentation.}
We train three 78.1M-parameter denoisers with the same architecture, initial weights, and vocabulary. Adjusting SentencePiece Unigram scores \citep{kudo2018} changes segmentation while preserving token strings and IDs. The coarse, medium, and fine segmentations average 1.31/2.59/4.23 tokens per whitespace-delimited word. All models use the MDLM objective \citep{sahoo2024} and see about 3B UTF-8 bytes from WikiText-103 \citep{merity2016}, so source-text exposure is matched across tokenizations. We test these findings beyond controlled models with pretrained LLaDA-8B-Base.

\paragraph{Evaluation.}
All segmentations are evaluated on the same source text. Whitespace-delimited words define lexical boundaries independently of tokenization. Oracle reconstruction ranks positions by confidence, defined as the maximum clean-token probability. It scores selected reference tokens before revealing their correct values. The resulting loss measures conditional prediction along the reconstruction trajectory. Appendix~\ref{app:setup} describes the datasets, protocols, and uncertainty estimates.

\section{Words as Dependency Groups}
\label{sec:conditioning}

\paragraph{Measuring conditioning cost.}
We compare the loss reduction from revealing a partner in same-word and cross-word pairs. A larger reduction for same-word pairs would make word membership useful for choosing which tokens to predict together. Pairs are matched within the same reconstruction call on both token confidences and exact token distance (Appendix~\ref{app:matched-pairs}).

With both pieces hidden, we score one target, reveal its partner's correct value, and rescore that target. We repeat from the same masked state in the opposite direction, keeping all other context fixed. Let $\ell_i(V)=-\log p_\theta(x_i\mid V)$ be the reference loss given visible context $V$. The mean reduction is
\begin{equation}
D(V)=\tfrac12[\ell_i(V)-\ell_i(V,x_j)]+\tfrac12[\ell_j(V)-\ell_j(V,x_i)].
\label{eq:recovered-loss}
\end{equation}
The pair statistic $D$ measures the mean per-target loss reduction from revealing the other token, in nats. It quantifies conditioning omitted by parallel prediction.

\begin{wrapfigure}{R}{0.4\textwidth}
\vspace{-2pt}
\centering
\includegraphics[width=\linewidth]{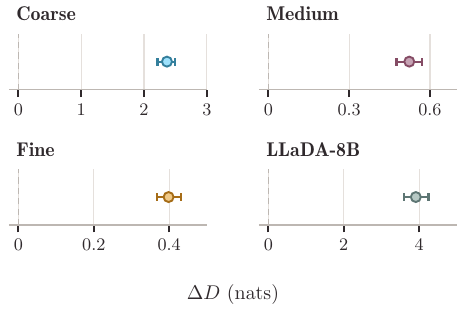}
\caption{Within-model conditioning advantage.}
\label{fig:matched-pairs}
\vspace{-4mm}
\end{wrapfigure}

\paragraph{Within-word advantage.}
Revealing a partner reduces loss more for same-word pairs in every model (Figure~\ref{fig:matched-pairs}). This holds on WikiText-103 and FineWeb-Edu \citep{lozhkov2024fineweb}. With confidence and distance matched, word membership adds information about which pieces to predict together. Separate boundary controls in Dream-7B and LLaDA favor lexical boundaries (Appendix~\ref{app:boundary-control}). In Figure~\ref{fig:matched-pairs}, $\Delta D$ is the extra reduction in a hidden partner's prediction loss for same-word pairs over matched cross-word pairs after revealing one piece. Bars show simultaneous 95\% intervals, with a separate scale for each model. Table~\ref{tab:matching-replication} reports the estimates.

\paragraph{Dependencies persist after hints.}
We keep two pieces of a word hidden and hold all other context fixed. We then reveal either another piece of that word or a cross-word hint matched on byte coverage and distances to the pair. The same-word hint reduces target loss more in every model. Even with this hint visible, revealing one hidden piece still reduces the other's loss. The same effect holds for pairs selected together by the decoder (Table~\ref{tab:hints}). Parallel prediction therefore omits useful conditioning even when part of the word is already visible. Appendix~\ref{app:matched-pairs} describes the cohorts and controls.

\section{Segmentation Changes Lexical States}
\label{sec:lexical-states}

Section~\ref{sec:conditioning} shows that pieces of the same word help predict one another. We now ask how segmentation changes the availability of these clues during training and reconstruction.

During training, each of a word's $m$ pieces is masked independently with probability $t$. Let $S_i$ denote the event that masked piece $i$ has a visible sibling. Independent masking gives the following probabilities:
\begingroup
\setlength{\abovedisplayskip}{4pt}
\setlength{\belowdisplayskip}{4pt}
\begin{align*}
P(\text{partial}\mid m,t)&=1-t^m-(1-t)^m,\\
P(S_i\mid i\text{ masked})&=1-t^{m-1}.
\end{align*}
\endgroup
At $t=0.5$, a masked piece of a four-piece word has a visible sibling with probability $0.875$. Finer segmentation makes visible siblings more common. Checkpoint probes show that models learn to use them: the prediction benefit grows during training and then stabilizes (Appendix~\ref{app:learning-dynamics}). Changing the masking distribution also changes how models use these clues, with tokenization and training bytes fixed (Appendix~\ref{app:training-corruption}).

\begin{figure}[!htbp]
\centering
\begin{minipage}{0.92\linewidth}
\includegraphics[width=\linewidth]{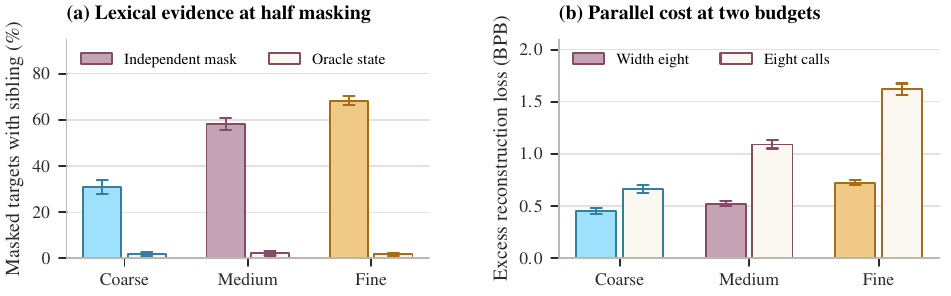}
\end{minipage}
\caption{{The lexical state and parallel cost both change with segmentation.} (a) Visible-sibling frequency at half masking: independent corruption versus width-one confidence-ordered oracle states. (b) Excess BPB over each model's sequential reference at fixed width eight and fixed eight calls. Error bars are paired 95\% bootstrap intervals.}
\label{fig:states-cost}
\end{figure}

We compare these training states with reconstruction from fully masked text, revealing one correct token at a time in confidence order. During reconstruction, a hidden token rarely has a visible piece of the same word (Figure~\ref{fig:states-cost}a). Words are mostly fully revealed or fully hidden, consistent with completing a word soon after its first piece is revealed. Shuffling reveal times while keeping batch sizes fixed produces more partly revealed words (Appendix~\ref{app:learning-dynamics}). The gap from independent masking grows with finer segmentation.

Training supplies sibling clues that reconstruction often withholds. Parallel prediction also prevents hidden pieces of the same word from conditioning on one another (Section~\ref{sec:conditioning}). We measure the loss associated with this omitted conditioning over complete reconstruction trajectories.

\section{The Price of Parallel Revelation}
\label{sec:price}

\paragraph{Parallel prediction cost.}
We reconstruct the same text with either eight tokens per call or eight calls in total. These budgets fix the token count per call or the average amount of source text per call, respectively. We subtract each model's loss under confidence-ordered, one-token-at-a-time reconstruction and report the difference in bits per source byte (BPB). The fine model has greater excess loss under both budgets (Figure~\ref{fig:states-cost}b). This holds at 16, 32, and 64 calls (Appendix~\ref{app:budget-sensitivity}), indicating higher parallel prediction cost under finer segmentation.

\paragraph{Within-word cost.}
We reconstruct text eight tokens at a time in all four models and measure the loss from parallel same-word prediction. For each token, we compare loss before and after revealing earlier same-call pieces of its word. We make this comparison with earlier same-call tokens from other words both hidden and visible. Averaging both reductions and summing over the trajectory gives the within-word contribution.

The within-word share of excess loss rises from about 38\% for coarse to 56\% for medium and 64\% for fine (Table~\ref{tab:attribution}). It is the largest component for medium and fine. Appendix~\ref{app:trajectory} gives the calculation and separates the remaining order effect.

\section{Predicted Word Groups in Infilling}
\label{sec:generation}

We test the decoding implications on frozen LLaDA-8B-Base. Once a piece of a predicted word is selected, we lower the priority of its other pieces for the rest of that call. This leaves more opportunities for later calls to condition on the revealed fragment.

The model fills 32-word FineWeb-Edu gaps using its own predictions in two, four, or eight calls. We compare the rule with confidence selection and four controls that shuffle boundaries but retain group sizes and the priority rule. These controls test whether predicted boundaries help beyond random grouping (Appendix~\ref{app:generation}).

\begin{wraptable}{R}{0.57\textwidth}
\vspace{-5pt}
\centering\small
\setlength{\tabcolsep}{3pt}
\renewcommand{\arraystretch}{1}
\begin{adjustbox}{max width=\linewidth}
\begin{tabular}{@{}lcc@{}}
\toprule
Metric & Confidence & Shuffled groups\\
\midrule
Multi-piece recall (pp) & $+1.10$ {\footnotesize $[0.62,1.62]$} & $+0.59$ {\footnotesize $[0.19,1.01]$}\\
PPL reduction (\%) & $28.00$ {\footnotesize $[22.70,32.87]$} & $19.35$ {\footnotesize $[14.92,23.58]$}\\
\midrule
BERTScore F1 ($\times100$) & $+2.19$ {\footnotesize $[1.44,2.94]$} & \textnormal{n/a}\\
METEOR ($\times100$) & $+0.59$ {\footnotesize $[0.32,0.86]$} & \textnormal{n/a}\\
Byte-edit error (pp) & $-1.11$ {\footnotesize $[-1.39,-0.83]$} & \textnormal{n/a}\\
\bottomrule
\end{tabular}
\end{adjustbox}
\caption{32-word infilling with matched calls. Brackets show 95\% intervals, simultaneous for the four primary contrasts (top two rows), pointwise otherwise. We average four shuffled controls. BERTScore is rescaled, pp means percentage points, and PPL reductions are relative.}
\label{tab:generation}
\vspace{-4pt}
\end{wraptable}

Exact multi-piece word recall measures complete-word recovery. GPT-2 conditional perplexity scores generated text given its left context \citep{radford2019}. The word rule improves both primary outcomes relative to confidence selection and matched shuffled groups (Table~\ref{tab:generation}). Relative to confidence selection, it raises BERTScore and METEOR and lowers byte-edit error. Gains over shuffled groups support predicted word boundaries for parallel token selection.

\section{Multilingual Implications}
\label{sec:multilingual}

\begin{wraptable}{R}{0.42\textwidth}
\vspace{-5mm}
\centering\small
\setlength{\tabcolsep}{3pt}
\begin{adjustbox}{max width=\linewidth}
\begin{tabular}{@{}lrrrrrr@{}}
\toprule
Language & en & es & de & tr & fi & ru\\
\midrule
Pieces/word & 1.31 & 1.94 & 2.59 & 3.06 & 2.52 & 3.87\\
Iterations & 14.2 & 27.0 & 26.6 & 25.6 & 28.8 & 29.5\\
\bottomrule
\end{tabular}
\end{adjustbox}
\caption{LLaDA on parallel FLORES-200 sentences. Iterations: mean calls to stay within 20\% of each language's 64-step oracle reference loss. Descriptive correlation with pieces/word: $r=0.74$.}
\label{tab:languages}
\vspace{-4pt}
\end{wraptable}

Under a shared tokenizer, words are split into different numbers of pieces across languages. This can change the within-word clues available at a fixed training mask rate and the token batch widths required at a fixed call budget.

We test whether within-word clues help across languages using parallel FLORES-200 sentences in LLaDA \citep{nllb2022}. For the same hidden target, revealing a piece of its word reduces loss more than revealing a matched piece of another word in all six languages (Appendix~\ref{app:multilingual}).

Languages with more pieces per word tend to require more calls to approach their own reference loss. English requires roughly half as many calls as the other five languages (Table~\ref{tab:languages}). The loss increase from reducing reconstruction from 64 to eight calls is also positively associated with pieces per word (Appendix~\ref{app:multilingual}). A shared masking rate and decoding budget can therefore expose languages to different within-word contexts during training and reconstruction. Schedules that account for word structure may help address these differences.

\finishwrap

\begin{samepage}
\section{Conclusion}
\label{sec:conclusion}

Word membership captures token dependencies beyond confidence and locality in masked diffusion language models. Finer segmentation increases both the gap in sibling visibility between training and reconstruction and the excess loss from parallel prediction. Matched-pair comparisons and fixed-target trajectory interventions connect these effects to omitted within-word conditioning. Using predicted word groups during infilling improves complete-word recovery and external conditional perplexity at matched decoding budgets. These findings support designing tokenization, masking, and decoding schedules together.
\par\end{samepage}

\paragraph{Discussion.}
Coarser tokens bundle dependent pieces, but they also change the distributions the model must learn. Appendix~\ref{app:segmentation} separates uncertainty, dependence, and model error in the parallel prediction loss.

\section*{Limitations}

The infilling results leave open how well the word rule transfers to unconstrained generation, other models, and other languages. Replication with more training seeds, matched byte contexts, and matched update budgets would clarify this transfer. Multilingual studies should separate segmentation from morphology, script, and frequency, and test linguistic units beyond whitespace-delimited words.

\section*{Acknowledgments}

This work was partially done during the Yandex School of Data Analysis (YSDA) Summer School. We are also grateful to the anonymous reviewers and the area chair at ACL Rolling Review for their constructive feedback, which helped strengthen this work.
\brainprintbibliography

\begin{appendixpart}
\section{Detailed Experimental Setup}
\label{app:setup}
\label{app:models}

\subsection{Models, Tokenizers and Training}

\paragraph{Architecture and tokenizers.}
The controlled models have 14 layers, hidden dimension 512, eight attention heads, intermediate dimension 2,752, RMSNorm epsilon $10^{-6}$, RoPE base $10^6$, SwiGLU, no dropout and tied embeddings: 78,100,992 parameters. Attention is bidirectional. The vocabulary contains 8,256 IDs. Mask ID 4 is excluded from the clean-token output distribution. For base Unigram score $s(v)$, NORMAL, USER\_DEFINED and BYTE pieces receive $s_\lambda(v)=s(v)-\lambda$. Other types, vocabulary strings, IDs and the normalizer are unchanged. Viterbi maximizes $\sum_{v\in z}s(v)-\lambda|z|$. Scores are not renormalized. Penalties are $+20.0$, $-5.404052734375$ and $-20.0$. The medium penalty is calibrated on the first 512 training records for target fertility 2.65, separately from evaluation calibration.

\paragraph{Training.}
Tokenizers are learned on the first 32 million training bytes, with byte fallback, character coverage 1.0, whitespace splitting, no script/digit splitting and no removal of extra whitespace. WikiText-103-raw-v1 supplies approximately 538M represented training bytes. Nonempty lines are tokenized with EOS and concatenated into successive 512-token sequences. The mask rate is sampled independently as $t\sim U[0.01,1]$. Cross-entropy over masked positions and clean-token classes is divided by $t$ and averaged over all positions. Global batch size is 64. AdamW uses peak/minimum learning rates $3\times10^{-4}/3\times10^{-5}$, betas $(0.9,0.95)$, weight decay 0.1, clipping 1, BF16 and 2,000 warmup updates followed by cosine decay. Seed 42 supplies the common initialization. Approximately 3B-byte exposure requires 24,018/54,655/91,785 updates. Expanded matching and complete-trajectory attribution use separately trained checkpoints with the same serialized tokenizers, verified corpus splits, paired model initialization and global batch. Common-window budget and visibility summaries report the original measurements. Checkpoint hashes and consumed-byte counts remain in companion provenance data.

\subsection{Evaluation Data and Cohorts}
\label{app:evaluation-data}

Table~\ref{tab:evaluation-cohorts} identifies the data used by each comparison. Experiment-specific eligibility and interventions are detailed in Appendices~\ref{app:matched-pairs} and~\ref{app:interventions}.

\begin{table}[htbp]
\centering\small
\begin{tabularx}{\linewidth}{@{}>{\raggedright\arraybackslash}p{.28\linewidth}>{\raggedright\arraybackslash}p{.25\linewidth}>{\raggedright\arraybackslash}X@{}}
\toprule
Comparison & Source & Evaluation sample\\
\midrule
Strict pair matching & WikiText-103 and FineWeb-Edu & WikiText: 2,523 windows (61 articles). FineWeb-Edu: 500 windows (500 articles). Total: 3,023 windows (561 articles)\\
Matching coverage controls & WikiText-103 & 2,523 windows from 61 articles\\
Sibling visibility & Validation source windows & 20 windows\\
Reconstruction budgets and attribution & Common WikiText test windows & 60 windows from 60 articles\\
Hint interventions and residual coupling & Original model-specific test cohorts & Pair and article counts in Table~\ref{tab:hints}\\
Training-corruption comparison & Shared fine-tokenizer target states & 1,896 states from 61 articles\\
Prediction-based infilling & Fresh FineWeb-Edu evaluation texts & 500 article URLs spanning 466 domains\\
Multilingual budgets & Parallel FLORES-200 sentences & Six languages. Original budget estimates in Table~\ref{tab:languages}\\
Multilingual fixed-target follow-up & FLORES-200 devtest & The same 150 aligned sentence IDs per language, across six languages\\
LLaDA and Dream boundary control & English FLORES-200 sentences & 200 sentences, eight candidate targets per sentence\\
\bottomrule
\end{tabularx}
\caption{Evaluation data by experiment. The combined matching cohort applies to strict pair matching. Other comparisons use their stated samples. Bootstrap sampling units and interval families are specified below and in individual protocols.}
\label{tab:evaluation-cohorts}
\end{table}

\paragraph{Common source windows.}
Articles are shuffled within split with seed 2468. Articles shorter than 300 UTF-8 bytes are excluded. Each source window is a Unicode-safe prefix capped at 510 bytes, shortened character by character until the controlled tokenizations fit 512 positions. The original cohort also requires a whole-word gap starting at an alphabetic word of at least five characters within 30 to 70\% of the window's character length. Candidate order uses seed $2468+\text{article ID}$. The first eligible gap includes that word and up to four following whitespace words. A suffix gap is not required for eligibility. Selection stops at 24 validation articles for calibration and 60 test articles. Mean sequence lengths for coarse, medium, and fine are 136/300/509. The 20-window lexical-state diagnostic is a separate validation subset and matches hidden-target counts exactly. Sibling visibility is computed over positions still masked at the matched snapshot.

\paragraph{Expanded sources.}
Strict matching combines WikiText test windows with additional FineWeb-Edu articles \citep{lozhkov2024fineweb}, as listed in Table~\ref{tab:evaluation-cohorts}. FineWeb-Edu uses the locked sample-10BT revision recorded in the provenance data. URLs are hash-ranked. One eligible common window with a 32-word gap is selected per article before scoring. The fresh source pool excludes exact overlap with prior evaluation.

\subsection{Reconstruction and Statistical Protocols}
\label{app:reconstruction-statistics}

\par\smallskip\noindent{Pretrained and numerical settings.}\quad
LLaDA-8B-Base uses a pinned revision, BF16 and evaluation mode, with no added tokenizer special tokens. Confidence excludes the mask class. Reference negative log-likelihood (NLL) and log normalizers use float32. Fast-tokenizer offsets assign source-word membership by maximal overlap. Ambiguous, overlapping and zero-coverage pair targets are excluded. In the complete-trajectory attribution, all four LLaDA contexts and the width-one path are scored at a common batch-eight shape, retaining the original batch-one confidence-selection paths. For the controlled models, the checked no-op contexts give the same results across query shapes.

\par\smallskip\noindent{Call budgets and denominators.}\quad
For a fixed budget of $B$ calls, let $r_s$ be the number of positions still masked before call $s$. That call reveals $\lceil r_s/(B-s+1)\rceil$ remaining positions. Width-one and width-eight trajectories instead use their stated fixed widths. Empty calls are omitted. Full reconstruction BPB divides total NLL by $\ln 2$ times the full source-window byte count, including whitespace. The local state comparison counts remaining targets, while pair effects average reference-loss changes in nats. These denominators are not interchangeable.

\label{app:budget-sensitivity}
The original 60-window budget check uses $B\in\{8,16,32,64\}$ and the checkpoints in Figure~\ref{fig:states-cost}. Relative to each model's confidence-ordered width-one trajectory, fine has greater excess BPB than coarse and medium at all four call budgets.

\par\smallskip\noindent{Uncertainty.}\quad
Expanded matching and trajectory attribution use 100,000 source-article bootstrap resamples. The original diagnostics use 2,000. Each bootstrap draw keeps all observations from a source article together. Repeated windows, targets and budgets do not count as independent articles. We distinguish pointwise intervals from simultaneous intervals across the model or outcome families specified with each experiment.

\section{Matching Support and Fixed-Target Controls}
\label{app:matched-pairs}

\paragraph{Strict comparison.}
The primary population consists of whitespace-delimited words containing only ASCII letters. Both tokens in each pair are selected in the same width-eight call. Exact window, pre-commit state and token distance are held fixed. The initial fully masked state is excluded in the expanded analysis. For each endpoint, matched probabilities differ by at most 0.025 and binary confidence logits by at most 0.25. Normalized pair midpoints differ by at most 0.10. Each control is used once. Calibration support and pair assignments are fixed before conditional outcomes are scored. Estimates weight comparisons equally. Intervals have simultaneous coverage over four models using the article bootstrap in Appendix~\ref{app:reconstruction-statistics}.

\begin{table}[htbp]
\centering\small\setlength{\tabcolsep}{4pt}
\begin{adjustbox}{max width=\linewidth}\begin{tabular}{lrcrc}
\toprule
 & \multicolumn{2}{c}{Original archived study} & \multicolumn{2}{c}{Expanded reproduction}\\
Model & Pairs & $\Delta D$ [pointwise CI] & Pairs & $\Delta D$ [simultaneous CI]\\
\midrule
Coarse & 184 & 2.356 [1.982, 2.746] & 8,776 & 2.365 [2.215, 2.497]\\
Medium & 121 & 0.484 [0.198, 0.775] & 6,708 & 0.523 [0.476, 0.571]\\
Fine & 132 & 0.370 [0.172, 0.559] & 6,867 & 0.398 [0.368, 0.432]\\
LLaDA-8B & 47 & 3.281 [2.186, 4.495] & 2,217 & 3.911 [3.593, 4.250]\\
\bottomrule
\end{tabular}\end{adjustbox}
\caption{Separate within-model contrasts of same-word minus cross-word recovered reference loss in nats. The original 60-window estimates and the new 3,023-window estimates use different controlled checkpoints and are not pooled. New intervals cover four models simultaneously at 95\%.}
\label{tab:matching-replication}
\end{table}

On FineWeb-Edu alone, the contrasts are positive: 2.233, 0.577, 0.469 and 3.890 nats for coarse, medium, fine and LLaDA, respectively. These interventions measure learned-model reference-loss changes, not true-distribution mutual information.

The original fine comparison has equal one-byte coverage throughout: same-word recovery is 0.631 nats versus 0.261 across words. Table~\ref{tab:matching-replication} reports their contrast and interval. In the original primary comparison, mean endpoint-confidence gaps range from 0.005 to 0.008 across models, with standardized differences below 0.01. These balance values describe the original small cohort, not the broader profiles. All four original contrasts remain positive under Bonferroni 98.75\% intervals.

\paragraph{Coverage sensitivity.}
On the 2,523-window WikiText cohort, the broad profile uses all hidden positions as potential controls, allows reuse and expands probability/logit/midpoint calipers to 0.10/1.0/0.25. It evaluates every newly covered comparison. A second profile expands only the control pool, retaining the original calipers and one-use controls. Both keep exact state and distance. The broad profile's endpoint-confidence standardized mean differences (SMDs) reach 0.214/0.261/0.225/0.110, and are accounted for in the residual-balance sensitivity. We regress pair contrasts on signed endpoint-probability, binary-logit and normalized-midpoint differences and report the intercept at zero imbalance, refitting within each article resample. Simultaneous intervals cover eight adjusted contrasts: two profiles across four models. Table~\ref{tab:coverage} displays the broad profile. In the control-pool-only profile, fine adds 11,067 comparisons and has adjusted effect $0.209\ [0.167,0.250]$ nats. All covered targets remain a subset of eligible pairs.

\begin{table}[htbp]
\centering\small
\begin{tabular}{lrrcc}
\toprule
Model & Added pairs & Coverage & Raw $\Delta D$ & Adjusted $\Delta D$ [CI]\\
\midrule
Coarse & 22,974 & 55.00\% & 2.091 & 2.132 [1.898, 2.322]\\
Medium & 67,967 & 21.42\% & 0.483 & 0.434 [0.385, 0.475]\\
Fine & 76,684 & 9.94\% & 0.422 & 0.335 [0.308, 0.358]\\
LLaDA-8B & 5,424 & 47.82\% & 3.082 & 3.146 [2.736, 3.577]\\
\bottomrule
\end{tabular}
\caption{Broad-control sensitivity on previously excluded comparisons. Coverage is total matched support, not the percentage of newly unique target tokens. Effects are nats per comparison. Adjusted intervals control eight contrasts across two expansion profiles and four models.}
\label{tab:coverage}
\end{table}

\paragraph{Hint intervention and residual coupling.}
For adjacent targets $i,j$ at the edge of a word containing at least three pieces, sibling hint $h$ is paired with outside-word control $c=i+j-h$. Both hints cover the same nonzero number of bytes, with distances to the targets exchanged. The target word and control start hidden. Other positions are randomly masked to about half the window. Revealing either hint leaves both targets hidden. Up to eight eligible pairs are sampled per article. Mean target NLL is $H(V)=\tfrac12[\ell_i(V)+\ell_j(V)]$. $D(V)$ is Equation~\ref{eq:recovered-loss}. Hint orientations are alternated. This cohort includes all valid whitespace-delimited words. The primary matching cohort is restricted to alphabetic words.

\begin{table}[htbp]
\centering\small\setlength{\tabcolsep}{3pt}
\begin{adjustbox}{max width=\linewidth}\begin{tabular}{lcccc}
\toprule
Model & Fixed pairs/articles & Sibling NLL advantage & Co-commit pairs/articles & Residual $D_s$\\
\midrule
Coarse & 282/56 & 1.777 [1.489, 2.054] & 112/44 & 1.929 [1.581, 2.268]\\
Medium & 479/60 & 0.664 [0.525, 0.815] & 212/58 & 1.464 [1.236, 1.685]\\
Fine & 480/60 & 0.507 [0.404, 0.605] & 445/60 & 1.181 [1.070, 1.297]\\
LLaDA-8B & 109/39 & 1.744 [1.349, 2.216] & 33/17 & 2.154 [1.471, 3.171]\\
\bottomrule
\end{tabular}\end{adjustbox}
\caption{Consolidated original hint controls, in nats with pointwise article-bootstrap 95\% intervals. The sibling advantage is $H_c-H_s$ on fixed pairs. Residual $D_s$ concerns actual confidence co-commits after sibling revelation. The cohorts differ.}
\label{tab:hints}
\end{table}

The fixed-target hint comparison and the residual-coupling analysis for pairs selected in the same call use different cohorts. Pairs selected in the same call are identified before the hint intervention. Eligibility uses text and tokenizer offsets before outcome analysis. Intervals resample complete articles.

\paragraph{Pretrained boundary control.}
\label{app:boundary-control}
English boundary probes use 200 FLORES-200 sentences and eight candidate targets per sentence. The real-boundary and pseudo-boundary contrasts are 1.346 versus 0.111 nats in LLaDA-8B-Base (1,413/1,470 pairs), and 0.441 versus $-0.007$ nats in Dream-v0-7B-Base (1,409/1,491 pairs) \citep{ye2025}. These probes match target, context and token distance. Endpoint-confidence matching is a separate evaluation.

\section{Intervention and Generation Details}
\label{app:interventions}

\subsection{Training Corruption}
\label{app:training-corruption}
The fine tokenizer and 3B-byte budget are fixed across six models: seeds 42 and 43, each with independent and identically distributed (IID) masking, a 50:50 IID/whole-word mixture, and a 50:50 IID/size-permuted-group mixture. Permutation preserves the group-size multiset. Before scoring the shared states, we uniformly select up to four distinct valid targets per window. Selection does not depend on model confidence or observed outcomes. Each target word is fully masked near half masking. A sibling and its equal-distance, equal-byte outside-word control begin hidden. All six checkpoints score identical targets and mask arrays (Table~\ref{tab:evaluation-cohorts}).

The primary contrast subtracts the word-mixture NLL from each control NLL with an outside-word hint visible. We average within each article and over the two seeds. There are 10,000 paired article-bootstrap draws. 97.5\% intervals control the two primary comparisons. Each bootstrap draw keeps both seeds together, and intervals are conditional on these two initializations. The loss difference between sibling and outside-word hints is a secondary measure of dependence on within-word clues, reported with pointwise 95\% article intervals.

With an outside-word hint visible, the word mixture lowers NLL by $0.029\ [0.003,0.056]$ nats relative to independent masking. The reduction relative to the permutation control is $0.033\ [0.010,0.056]$ nats. The advantage of sibling over outside-word hints falls by $0.175\ [0.142,0.208]$ and $0.082\ [0.053,0.111]$ nats, respectively. The masking distribution therefore changes how models use within-word clues even with tokenization and training bytes fixed.

\subsection{Learning Dynamics}
\label{app:learning-dynamics}

The archived checkpoint study uses an additional segmentation grid with 1.60/2.65/4.90 pieces per word, separate from the main 1.307/2.588/4.234 grid. The score is the reference-loss reduction from revealing sibling pieces divided by target loss when the word is hidden. Between 50M and 3B training bytes, it grows from 0.159 to 0.672, 0.427 to 0.729 and 0.532 to 0.796 for coarse, medium and fine. Extending training to 15B bytes changes the terminal values by less than 0.011.

In separate 32-call reconstructions on this grid, 14.9/11.7/11.5\% of multi-piece words are partially revealed halfway through for coarse/medium/fine, versus 66.6/74.5/83.9\% after shuffling commit times at fixed batch sizes. This pattern is consistent with revealing pieces of the same word close together in the reconstruction trajectory. These word-level fractions use different windows from Figure~\ref{fig:states-cost}a.

\subsection{Complete-Trajectory Allocation}
\label{app:trajectory}

The four-context comparison includes every target along complete width-eight reconstructions of 60 common articles. We keep the selected targets, context before each call, and original confidence order fixed. For target $i$, let $W_i$ be earlier same-call siblings and $C_i$ earlier same-call tokens from other words. Write $a_i=\ell_i(V)$, $b_i=\ell_i(V,W_i)$, $c_i=\ell_i(V,C_i)$ and $d_i=\ell_i(V,W_i,C_i)$. A symmetric allocation gives
\begin{equation*}
\begin{aligned}
\omega_i&=\tfrac12[(a_i-b_i)+(c_i-d_i)],\\
\chi_i&=\tfrac12[(a_i-c_i)+(b_i-d_i)].
\end{aligned}
\end{equation*}
Here $\omega_i$ is the loss recovered by within-word conditioning and $\chi_i$ the loss recovered by conditioning on other words. Averaging the word-context gain with other-word tokens hidden and visible splits their interaction symmetrically. After summing and converting to BPB,
\begin{equation*}
L_{8}-L_{1}=W+C+R,
\end{equation*}
where $R$ is the difference between sequential scoring in the fixed width-eight order and the separately traced dynamic width-one trajectory. Signed contributions are retained.

Earlier same-call pieces are partitioned by source whitespace-word membership. Unassigned tokens have no sibling group. We sum signed contributions, normalize within article by source bytes, then average articles equally. Recovery intervals are simultaneous over four models. Share intervals are pointwise article-bootstrap 95\%, using 100,000 draws. This allocates loss on this oracle path, without attributing all training/inference mismatch or estimating true-distribution total correlation.

\begin{table}[htbp]
\centering\small\setlength{\tabcolsep}{4pt}
\begin{adjustbox}{max width=\linewidth}\begin{tabular}{lccccc}
\toprule
Model & Excess & \makecell{Within-word\\$W$ [CI]} & \makecell{Other-word\\$C$} & \makecell{Order\\$R$} & \makecell{Within-word\\share}\\
\midrule
Coarse & 0.456 & 0.175 [0.148, 0.203] & 0.278 & 0.003 & 38.3\%\\
Medium & 0.545 & 0.305 [0.279, 0.332] & 0.228 & 0.012 & 56.0\%\\
Fine & 0.739 & 0.474 [0.447, 0.502] & 0.241 & 0.024 & 64.1\%\\
LLaDA-8B & 0.411 & 0.089 [0.072, 0.108] & 0.312 & 0.010 & 21.7\%\\
\bottomrule
\end{tabular}\end{adjustbox}
\caption{Complete-trajectory attribution at width eight on the reproduction checkpoints and LLaDA. All loss entries are BPB. $W+C+R$ equals excess before rounding. Recovery intervals have simultaneous 95\% coverage over four models. Fine's within-word share has pointwise interval $[62.4,65.9]\%$. These measurements use different controlled weights from the archived budget comparison in Figure~\ref{fig:states-cost}.}
\label{tab:attribution}
\end{table}

\subsection{Prediction-Based Evaluation}
\label{app:generation}

After each selection, the fixed policy subtracts 1 from the log-confidence scores of remaining tokens in the same group. Selection continues until the prescribed quota is filled. Visible tokens and current argmax predictions define word-start groups. Source boundaries and reference piece categories are used only for scoring. Four control seeds (2468, 13579, 97531 and 314159) permute adjacent fully hidden group lengths within active regions at the current state of each decoding method. Partly visible groups stay intact. Group-size multisets and active within-group pair-distance histograms are preserved. No spatial penalty is used.

The source revision, policy, budgets 2/4/8, and eligibility criteria are fixed before generating outputs. Each gap has 32 reference words, but receives a common 38-mask canvas rather than its reference token length. All methods share initial masks and token counts per call. The 16,000 distinct reference word positions include 3,057 multi-piece positions. Budget repetitions do not change these counts. Recall uses minimum word-edit alignment after NFKC and whitespace normalization.

GPT-2 scores only generated tokens conditional on the visible left prefix, through the shorter paired output word sequence, capped at 32 words. The reference gap is not scored. The absolute PPL of the word rule can therefore differ between comparator pairs. Empty outputs remain in reference/edit metrics but have no PPL observation. The primary infilling family comprises multi-piece recall and external PPL, each against confidence and mean shuffled grouping. Budgets are averaged within article before 100,000 article resamples. These four intervals have simultaneous 95\% coverage. Other metric intervals are pointwise.

We also report reference-similarity metrics alongside the two primary outcomes. BERTScore \citep{zhang2020bertscore} uses pinned RoBERTa-large layer 17, float32, no IDF and the English rescaling baseline. METEOR \citep{banerjee2005meteor} uses the pinned NLTK default implementation with WordNet.

\subsection{Multilingual Evaluation}
\label{app:multilingual}

\par\smallskip\noindent{Budget comparison.}\quad
The multilingual budget comparison uses the proportional quota in Appendix~\ref{app:reconstruction-statistics}, measuring mean iterations needed to stay within 20\% of each language's own 64-step oracle loss. Table~\ref{tab:languages} retains the original estimates. The fixed-target follow-up below is a separate evaluation.

The original evaluation also measures the BPB increase when reducing the budget from 64 to eight oracle calls. The increases are 0.373/\allowbreak{}0.773/\allowbreak{}0.823/\allowbreak{}0.825/\allowbreak{}0.858/\allowbreak{}0.861 for English/\allowbreak{}Spanish/\allowbreak{}German/\allowbreak{}Turkish/\allowbreak{}Finnish/\allowbreak{}Russian. Their Pearson correlation with pieces per word is 0.77, alongside 0.74 for the relative-reference iteration budget. Both associations are descriptive across six language means and reflect model competence and source-language statistics alongside segmentation.

\par\smallskip\noindent{Original pair-conditioning probes.}\quad
The original FLORES-200 probes match target, context and token distance. Same-word pairs have greater mutual-conditioning gains than cross-word pairs in English/German/Turkish/Finnish, with mean differences 0.40/1.97/1.63/2.28 nats. These within-language pair contrasts complement the same-target hint intervention.

\par\smallskip\noindent{Fixed-target follow-up.}\quad
The follow-up evaluation uses LLaDA with frozen weights and the same 150 parallel FLORES-200 devtest sentence IDs in all six languages. Probe states occur near remaining-mask fractions 0.75, 0.50 and 0.25 along confidence width-eight oracle trajectories. The primary intervention keeps each hidden target and background fixed. A correct sibling and a correct outside-word hint have opposite equal token distances of at most eight and equal hint-byte lengths. Up to four distinct eligible targets are sampled with fixed seeds, with inverse inclusion weights. The primary population includes all valid whitespace-delimited words. Effects average source articles equally. 10,000 article-URL bootstrap draws and 99.1667\% per-language intervals control the six-language family at 95\%.

\begin{table}[htbp]
\centering\small
\begin{tabular}{lrrc}
\toprule
Language & Target states & Supported articles & Sibling advantage, nats [CI]\\
\midrule
English & 136 & 47 & 2.713 [1.391, 4.165]\\
Spanish & 1,046 & 124 & 2.565 [2.261, 2.884]\\
German & 1,075 & 123 & 2.082 [1.775, 2.389]\\
Turkish & 1,417 & 125 & 1.223 [1.023, 1.433]\\
Finnish & 1,355 & 125 & 1.038 [0.832, 1.242]\\
Russian & 1,563 & 125 & 0.736 [0.589, 0.883]\\
\bottomrule
\end{tabular}
\caption{Follow-up fixed-target LLaDA hint comparison on parallel FLORES-200 sentences. Intervals jointly cover six language contrasts at 95\%. Counts describe sampled eligible states and articles supporting the intervention.}
\label{tab:multilingual-hints}
\end{table}

\section{Segmentation and Parallel Prediction}
\label{app:segmentation}

\enlargethispage{\baselineskip}

For a fixed visible context, let $P$ be the true joint distribution of hidden tokens, $P_i$ its marginals and $q_i$ the model's per-position predictions. Expected parallel NLL decomposes as
\begin{equation*}
\begin{aligned}
\mathcal L_{\parallel}
&=H(P)+\operatorname{TC}(P)
  +\sum_i\operatorname{KL}(P_i\Vert q_i),\\
\operatorname{TC}(P)&=\sum_i H(P_i)-H(P).
\end{aligned}
\end{equation*}
The decomposition separates joint uncertainty from dependence omitted by factorized prediction and the error in the model marginals. Segmentation changes the prediction units, so the dependence term alone does not determine total loss.
\end{appendixpart}
\end{document}